\documentclass{article}
\usepackage{spconf,amsmath,graphicx}
\usepackage{booktabs}
\usepackage{xcolor}
\usepackage{url} % DOIs in the references
\usepackage{stfloats} % figure*[b]: the title block rules out a wide figure at the top of page 1

\usepackage{enumitem}
\setlist{nosep, leftmargin=14pt}

\def\L{{\cal L}}

\newcommand{\figref}[1]{Fig.~\ref{#1}}
\newcommand{\tabref}[1]{Table~\ref{#1}}

\newcommand{\plabel}[1]{\textsf{\textbf{\scriptsize(#1)}}}
\newsavebox{\panelbox}
\newcommand{\rowhead}[5]{\makebox[\linewidth][l]{\scriptsize\sffamily
  \makebox[0pt][l]{\plabel{#1}\ #2}\hspace*{#3\linewidth}%
  \makebox[#4\linewidth]{Slice-wise}\hspace*{#5\linewidth}%
  \makebox[#4\linewidth]{Block-wise}\hspace*{#5\linewidth}%
  \makebox[#4\linewidth]{Fully 3D}}}

\makeatletter
\g@addto@macro\@floatboxreset{\small}
\long\def\@makecaption#1#2{\vskip 4pt
 \setbox\@tempboxa\hbox{#1. #2}
 \ifdim \wd\@tempboxa >\hsize #1. #2\par \else \hbox
to\hsize{\hfil\box\@tempboxa\hfil}
 \fi}
\makeatother

\makeatletter
\renewcommand\subsection{\@startsection{subsection}{2}{\z@}{-2ex\@plus -0.5ex\@minus -.2ex}{0.8ex\@plus .2ex}{}}
\makeatother

\newif\ifcompactbackmatter
\compactbackmattertrue % on since the DOIs were added to the references
\makeatletter
\newcommand{\minorheading}[1]{\par\addvspace{1.2ex plus .3ex}\noindent{\bfseries #1}\par\nobreak\vspace{0.4ex}%
  \@afterindentfalse\@afterheading}
\newcommand{\backmatterheading}[2]{\ifcompactbackmatter\minorheading{#1}\else\section{#1}\label{#2}\fi}
\ifcompactbackmatter
\def\thebibliography#1{\minorheading{References}\list
 {[\arabic{enumi}]}{\settowidth\labelwidth{[#1]}\leftmargin\labelwidth
 \advance\leftmargin\labelsep
 \usecounter{enumi}}
 \def\newblock{\hskip .11em plus .33em minus .07em}
 \sloppy\clubpenalty4000\widowpenalty4000
 \sfcode`\.=1000\relax}
\fi
\makeatother

\title{3D INRs that Fit: Implicit Neural Representations for MRI Reconstruction On Various Datasets and Hardware}
\name{\parbox{0.97\textwidth}{\centering\normalsize
Daniel Haselbeck$^{1,*}$ and Natascha Niessen$^{1,2,*}$,
Veronika Spieker$^{1,3,4}$, 
Ana Beatriz Solana$^{2,5}$,
Florian Wiesinger$^{2}$, %?
Carolin M. Pirkl$^{2}$, %?
Marco Oechsner$^{6}$, Boris-Stephan Rauchmann$^{6}$, Robert Perneczky$^{6}$, %?
Marion I. Menzel$^{2,9,10}$,
Julia A. Schnabel$^{1,3,7,8}$,
and the PREDICTOM consortium}}
\address{\parbox{0.97\textwidth}{\centering\small
$^{1}$Computational Imaging and AI in Medicine, Technical University of Munich, Munich, Germany;
$^{2}$GE HealthCare, Munich, Germany;
$^{3}$Institute of Machine Learning in Biomedical Imaging, Helmholtz Munich, Neuherberg, Germany;
$^{4}$Department of Radiology, Boston Children's Hospital, Harvard Medical School, Boston, United States of America;
$^{5}$Department of Neuroimaging, King's College London, London, United Kingdom;
$^{6}$Institute for Neuroradiology, LMU University Hospital, LMU Munich, Munich, Germany;
$^{7}$Munich Center for Machine Learning, Munich, Germany;
$^{8}$School of Biomedical Engineering and Imaging Sciences, King's College London, London, United Kingdom;
$^{9}$Technische Hochschule Ingolstadt, Ingolstadt, Germany;
$^{10}$School of Natural Sciences, Technical University of Munich, Garching, Germany.
$^{*}$Equal contribution.}}
\begin{document}
\ninept
\maketitle
%
% Float order matters: a wide figure lands on the page after the one its source is on,
% so the sources below sit where they put each figure next to the text discussing it.
\begin{figure*}[b]
  \begin{minipage}[t]{0.80\textwidth}\vspace{0pt}
    \includegraphics[width=\linewidth]{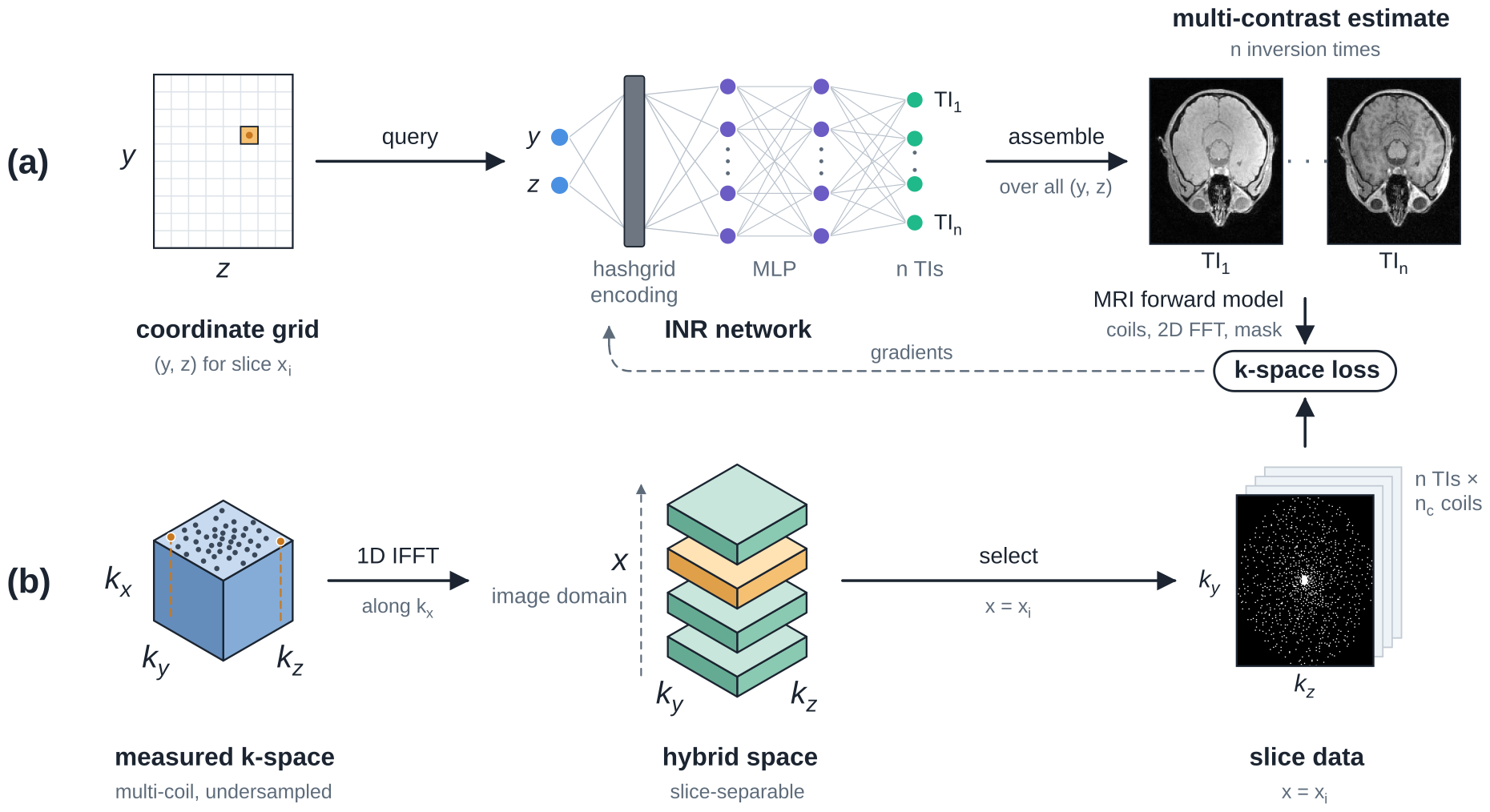}
  \end{minipage}\hfill
  \begin{minipage}[t]{0.185\textwidth}\vspace{0pt}\centering\scriptsize\sffamily
    \makebox[\linewidth][l]{\textbf{\footnotesize(c)}}\\[-2pt]
    \includegraphics[width=\linewidth,trim=233 157 1086 10,clip]{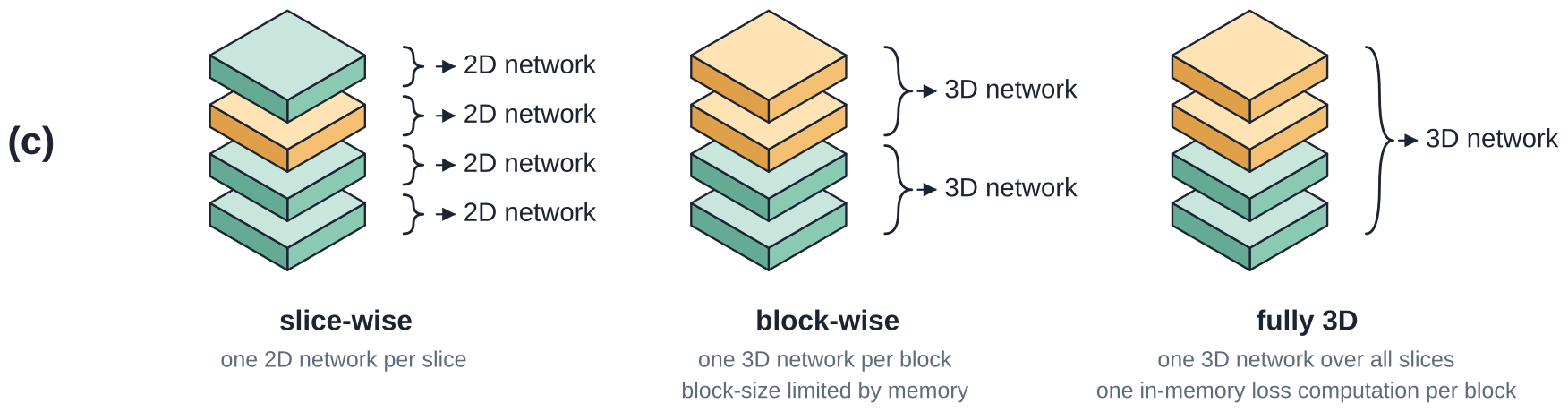}\\
    \textbf{slice-wise}\\[3pt]
    \includegraphics[width=\linewidth,trim=771 157 548 10,clip]{figures/individual/training_modes.png}\\
    \textbf{block-wise}\\[3pt]
    \includegraphics[width=\linewidth,trim=1308 157 10 10,clip]{figures/individual/training_modes.png}\\
    \textbf{fully 3D}
  \end{minipage}
  \caption{INR reconstruction.
  (a) Network and training loop of a 2D INR; 3D networks take one more coordinate as input.
  (b) Data preparation: in hybrid space, data consistency can be computed for each slice separately.
  (c) Training modes; highlighted slices are held in GPU memory at the same time.}
  \label{fig:pipeline}
\end{figure*}
\begin{abstract}
Implicit neural representations (INRs) fitted to a single scan can recover high-quality images from strongly
undersampled MRI data. However, as 3D data tensors are large, volumes are often reconstructed slice by slice,
which ignores the correlation between neighboring slices and causes inconsistencies across them.
We present a 3D INR reconstruction that exploits this correlation to improve image quality without
further measurements, while staying efficient in memory and computation.
On multi-contrast data, we compare slice-wise, block-wise, and fully 3D INRs, the latter trained with
gradient accumulation, in terms of reconstruction quality and computation time.
At similar reconstruction times, 3D INRs reach higher image quality and through-plane consistency and
overtrain more slowly, and the fully 3D network needs the fewest parameters.
Hyperparameters tuned on multi-contrast data also transfer well to standard T1-weighted data, where INRs
reach similar quality as state-of-the-art methods. A demo of our code is available at https://github.com/compai-lab/2026-isbi-haselbeck-niessen.

\end{abstract}
\begin{keywords}
Implicit neural representations, MRI reconstruction, 3D reconstruction, multi-contrast MRI, gradient accumulation
\end{keywords}
%
% source on page 1, so the figure sits on top of page 2
\begin{figure*}[t]
  \centering
  \includegraphics[width=\textwidth]{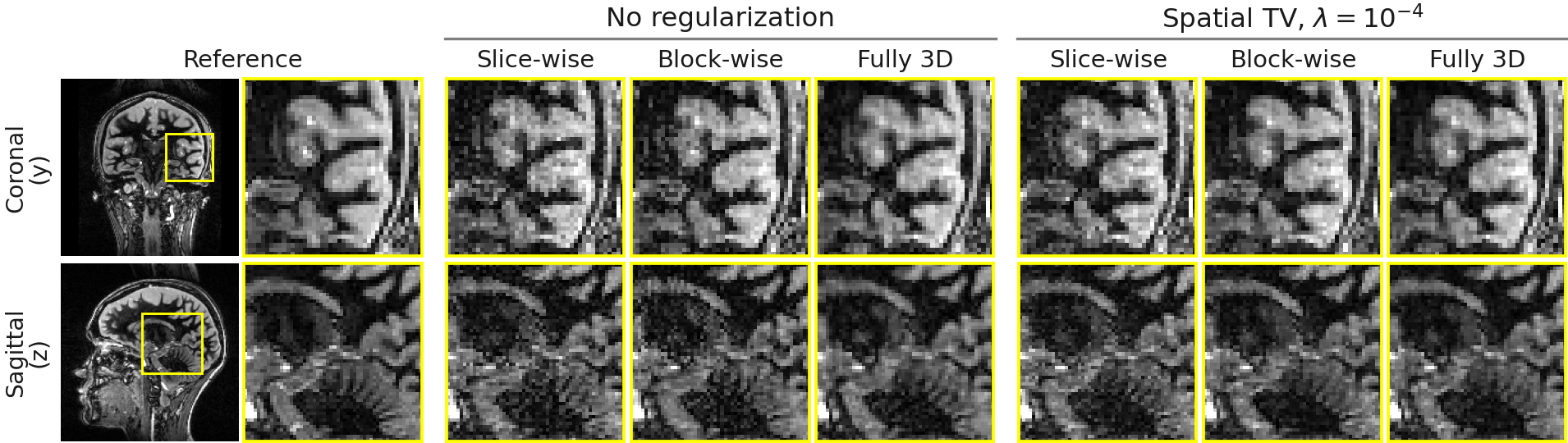}
  \caption{All methods at $1.5$\,mm resolution, $R\approx20$, without and with TV regularization, zoomed in.}
  \label{fig:recon}
\end{figure*}
\section{Introduction}\label{sec:intro}
Implicit neural representations (INRs) are networks that take spatial coordinates as input and return the image
value at that location, and thus represent an image or volume compactly. 
%As neural networks, they are much more compact than the image data they represent.
In medical imaging, they are promising for strongly undersampled inverse problems, especially for multi-contrast data,
where anatomy shared between the contrasts can be exploited~\cite{INR_MPnRAGE}. %Because they can separate
% IF space - why is INR particularly good for multi-contrast? A: Can make use of anatomical redundancies without bleeding intensity
In MRI, most INRs predict image intensities~\cite{Spatiotemporal_INR,refine_more,summit}, which permits spatial regularization
and lets their spectral bias suppress noise; INRs in k-space exist as well~\cite{neural_implicit_kspace}.
To fit such an INR, the network is evaluated on the voxel grid, its output is weighted with the coil sensitivities and
Fourier transformed, and the result is compared with the acquired k-space samples (\figref{fig:pipeline}a).

As these operations act on large multi-dimensional tensors and are GPU-memory-intensive, INRs are usually
restricted to 2D slices~\cite{Spatiotemporal_INR,refine_more} rather than full volumes.
For 3D acquisitions, an inverse 1D Fourier transform along the readout direction yields a hybrid space between
image and k-space in which the slices are independent (\figref{fig:pipeline}b).
%citation anisotropic INR paper (SUMMIT); new 3D INR paper; the Calgaris Campinas Dataset

Separate 2D networks can then be trained per slice with little memory and stacked into a volume,
but each of them ignores the strongly correlated data of the neighboring slices.

Here, we reconstruct volumes with 3D networks that include neighboring slices while respecting memory limits,
improving image quality, consistency across slices, and parameter efficiency (\figref{fig:pipeline}c).

\section{Methods}\label{sec:methods}
\subsection{Reconstruction methods}
Besides the slice-wise baseline, we propose two methods based on 3D networks (\figref{fig:pipeline}c):
block-wise reconstruction gives each network as many neighboring slices as fit into memory (16 in all experiments),
and fully 3D reconstruction represents the entire volume with a single network.

All methods share the architecture in \figref{fig:pipeline}a, a hashgrid encoding~\cite{hashgrid_encoding} followed by an MLP
with one output per encode image contrast, and fit its weights $\theta$ by minimizing
\begin{equation}
\L(\theta)=\sum_{i,t,c}\bigl\| M_t F C_c\, f_\theta(x_i)_t - y_{i,t,c} \bigr\| + \lambda\,\mathrm{TV}(f_\theta),
\label{eq:loss}
\end{equation}
where $f_\theta(x_i)_t$ is the image of slice $x_i$ at contrast $t$, $C_c$ the sensitivity of coil $c$, $F$ the 2D Fourier transform,
$M_t$ the sampling mask, and $y_{i,t,c}$ the corresponding hybrid-space data; $\lambda$ weights an optional TV term.
\\
On GPUs with less memory, fully 3D training splits the loss computation into chunks that fit into memory
and sums their gradients. The optimizer only steps once all chunks of the volume are processed, so each update
equals that of a single pass over the full volume, for any chunk size.

\begin{figure}[t]
  \centering
  \begin{minipage}[t]{0.495\columnwidth}\centering
    {\scriptsize\sffamily\plabel{a}\ No regularization}\\[1pt]
    \includegraphics[width=\linewidth]{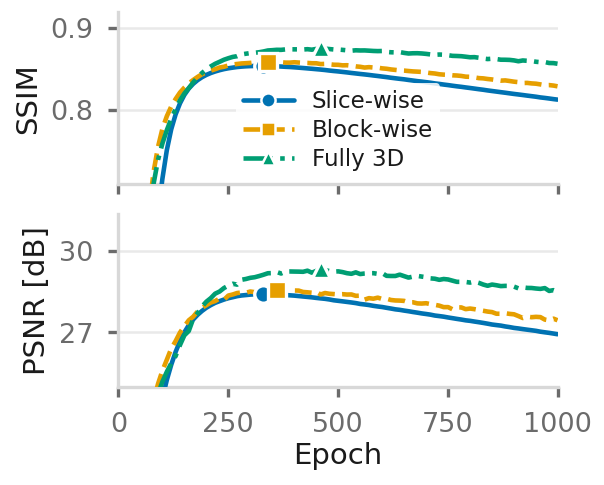}
  \end{minipage}\hfill
  \begin{minipage}[t]{0.495\columnwidth}\centering
    {\scriptsize\sffamily\plabel{b}\ Spatial TV, $\lambda=10^{-4}$}\\[1pt]
    \includegraphics[width=\linewidth]{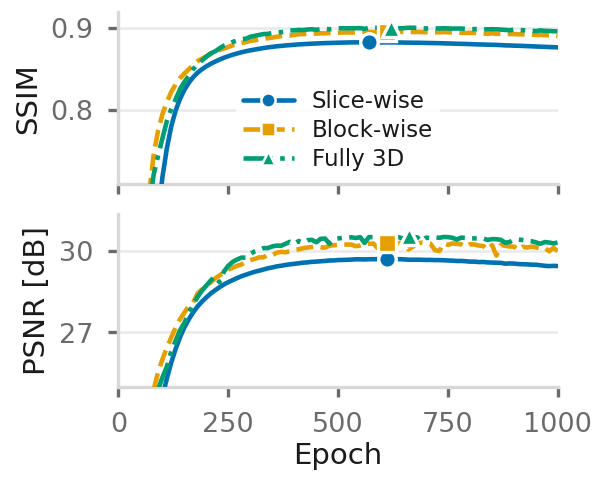}
  \end{minipage}\\[3pt]
  \rowhead{c}{No reg.}{0.0723}{0.289}{0.0151}\\
  \includegraphics[width=\columnwidth,trim=0 12 0 0,clip]{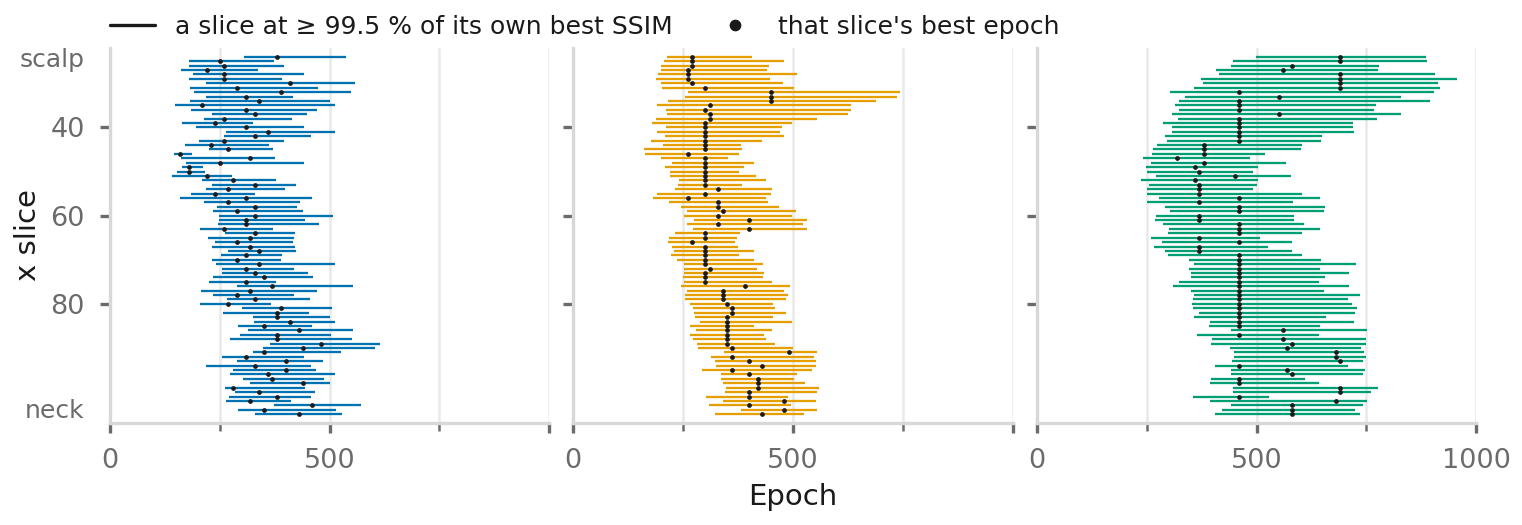}\\[2pt]
  \rowhead{d}{TV}{0.0723}{0.289}{0.0151}\\
  \includegraphics[width=\columnwidth,trim=0 0 0 10.5,clip]{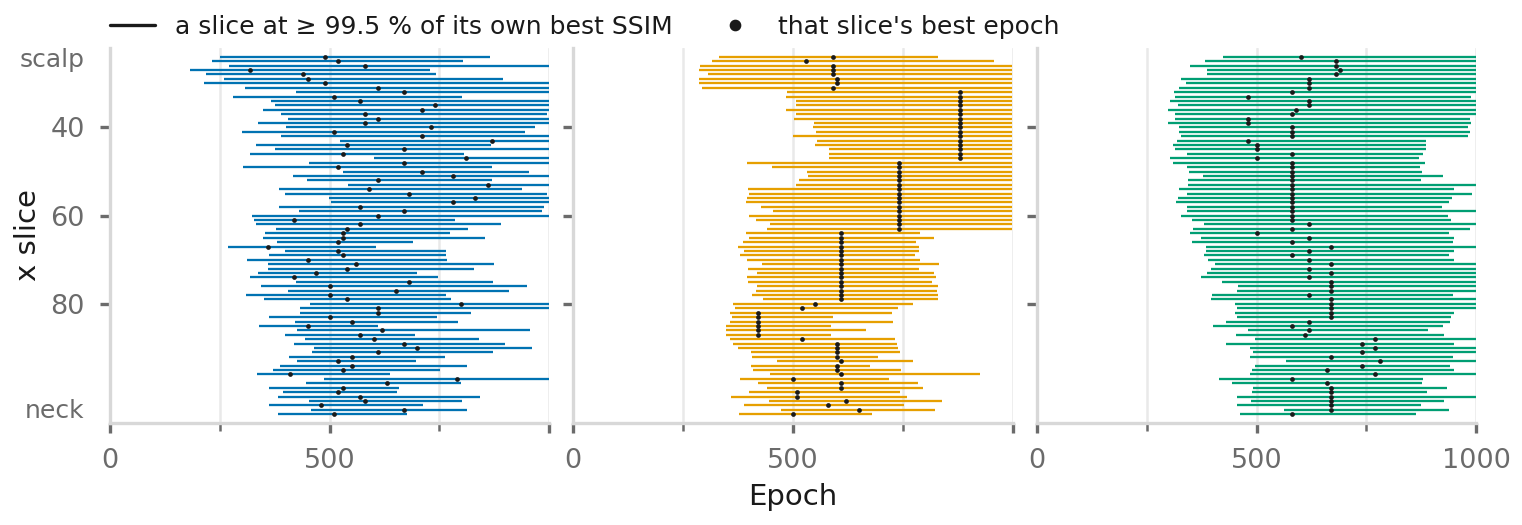}
  \caption{Overtraining at $R\approx20$.
  (a,b) Brain-masked metrics over epochs, averaged over TIs, with the volume-wide peaks marked.
  (c,d) Per-slice SSIM peaks and near-peak epoch windows.}
  \label{fig:overtraining}
\end{figure}

\subsection{Data and evaluation}
We use Cartesian multi-inversion MPnRAGE brain data~\cite{MPnRAGE,MPnRAGE_acquisition} of two healthy volunteers,
acquired at 3T (SIGNA\texttrademark{} Premier, GE HealthCare, Chicago, USA).
Image quality is assessed on fully sampled $1.5$\,mm$^3$ isotropic scans with 12 TIs,
which we undersample retrospectively to $R\approx20$ (see~\cite{INR_MPnRAGE} for details).

After tuning each method's hyperparameters, we compare its reconstructions with the fully sampled reference
using PSNR and SSIM inside a brain mask, which correlate well with radiological assessment~\cite{brain_masked_metrics}.
Total variation (TV), the mean absolute difference between neighboring voxels, serves both as a regularizer
and, relative to the reference, as a measure of roughness.

Reconstruction times are measured on a clinical $1.0$\,mm$^3$ MPnRAGE acquisition, prospectively undersampled 
at $R\approx 20$, whose raw k-space
holds $240\times240\times192$ samples for 12 TIs and 12 coils. We use two GPUs: an NVIDIA H100 NVL (96\,GB) in a research
workstation and a consumer NVIDIA RTX 3080 (10\,GB), where fully 3D training requires gradient accumulation.
Hyperparameters for this resolution are tuned on a simulated $1.0$\,mm$^3$ MPnRAGE acquisition
based on BrainWeb tissue labels~\cite{brainweb1,brainweb2}.

To test the INR reconstructors' generalization to other datasets, we also compare them against conventional methods
(CG-SENSE, parallel imaging compressed sensing (PICS) with an L1-wavelet penalty~\cite{lustig2007sparse}, and locally low-rank (LLR) regularization~\cite{zhang2015llr})
on a $1.0$\,mm$^3$ resolution MPRAGE volume acquired
at $R\approx 8$. Without an available fully-sampled reference, we base our quality assessment on how closely each reconstruction fits the remaining 5\% of 
held-out k-space data when it is given only 95\% of the acquired data.

\section{Results}\label{sec:results}

\subsection{Overtraining and regularization}
Without regularization at $R\approx20$, fully 3D reconstruction is the best of the three methods and loses quality
most slowly when overtrained (\figref{fig:recon}, \figref{fig:overtraining}a).
As the per-slice peaks are broad and overlap, one number of training epochs can be chosen for all slices (\figref{fig:overtraining}c).

Weak TV regularization ($\lambda=10^{-4}$) reduces overtraining and narrows the gap between the methods:
their peaks occur later, reach higher SSIM and PSNR values, and lie closer together (\figref{fig:overtraining}b).
The windows around each peak become much wider, so different networks can be stopped after a fixed number of epochs,
and slices sharing a network more often reach their optimum at similar epochs (\figref{fig:overtraining}d).
Although $\lambda=3\cdot10^{-4}$ performs best on both datasets, we show the weaker $\lambda=10^{-4}$, which already brings much of
this benefit with less risk of smoothing out fine details (Sec.~\ref{sec:discussion}).

\begin{figure}[t]
  \centering
  \rowhead{a}{No reg.}{0.0922}{0.2899}{0.0152}\\
  \includegraphics[width=\columnwidth,trim=0 11.5 0 0,clip]{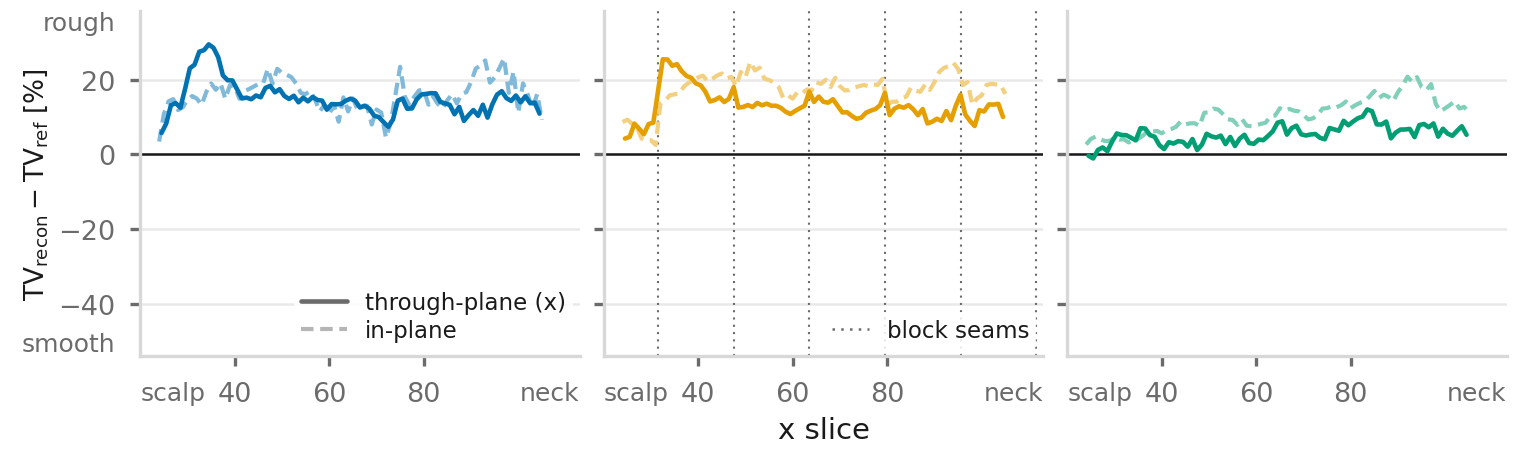}\\[2pt]
  \rowhead{b}{TV}{0.0922}{0.2899}{0.0152}\\
  \includegraphics[width=\columnwidth]{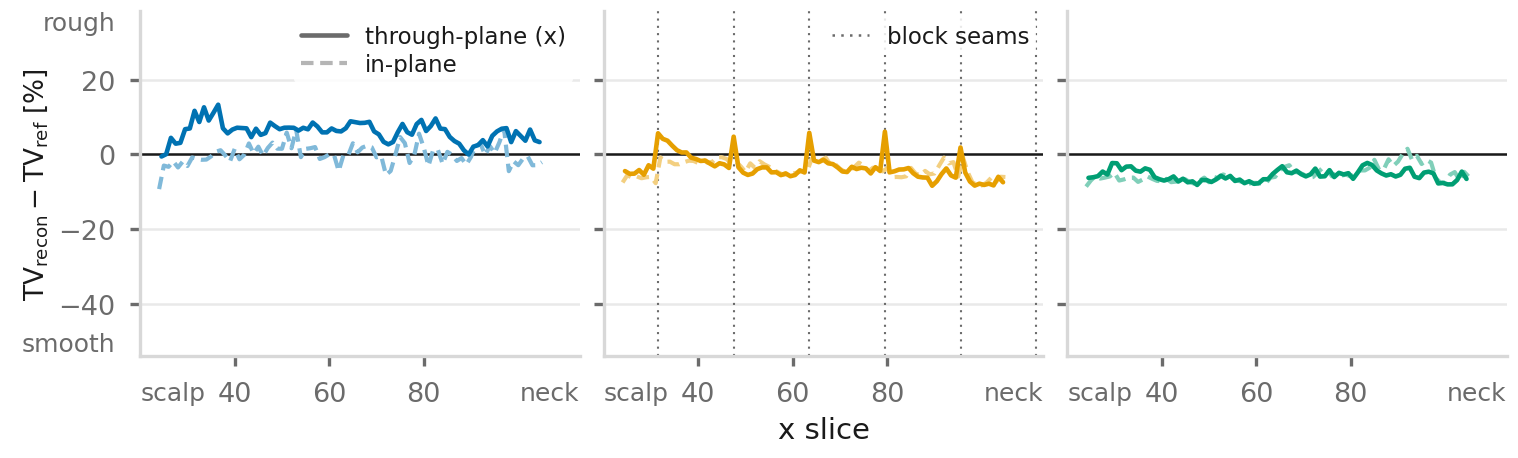}
  \caption{In- and through-plane TV per slice of the peak-SSIM reconstruction at $R\approx20$ compared to the reference's TV,
  without (a) and with (b) TV regularization.}
  \label{fig:tv}
\end{figure}

\begin{figure*}[t]
  \centering
  \includegraphics[width=0.9\textwidth]{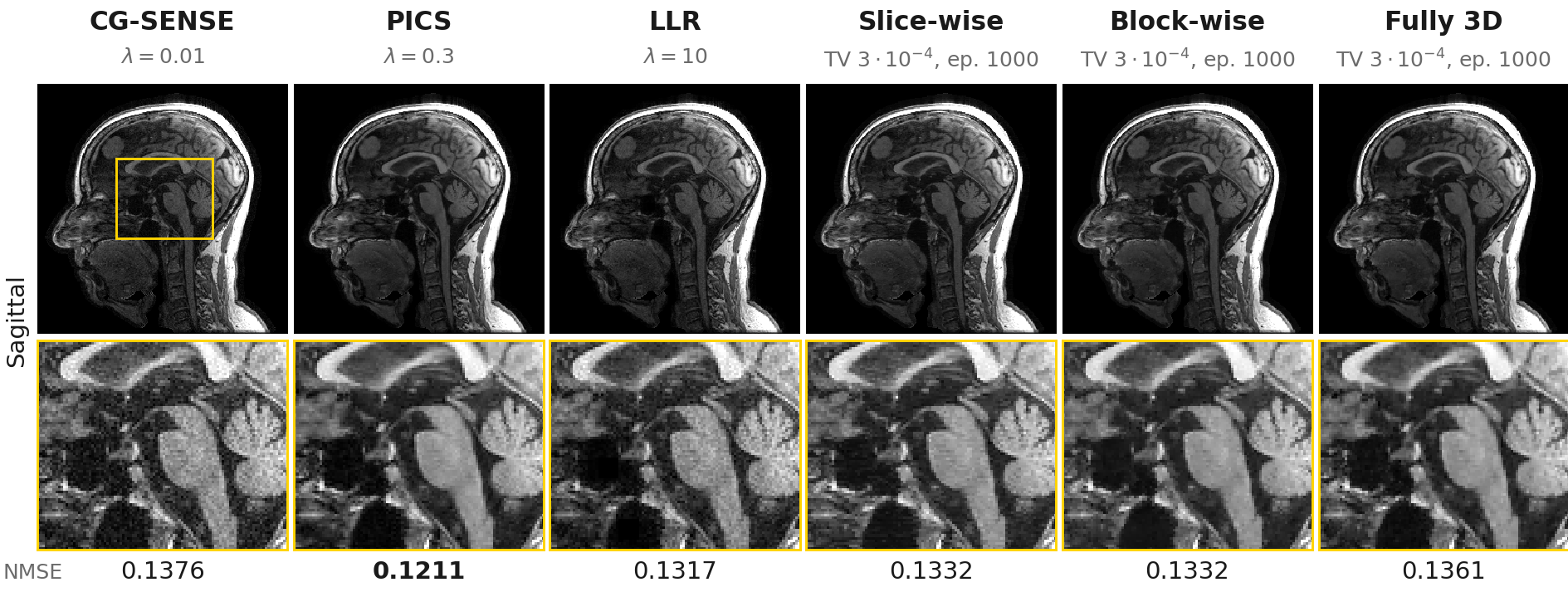}
  \caption{Sagittal reconstructions of the $1.0$\,mm$^3$ MPRAGE volume ($R\approx8$) with conventional methods (regularization weight $\lambda$)
  and INRs (TV, $\lambda=3\cdot10^{-4}$, epoch 1000), with zoomed region and the NMSE on held-out k-space data.}
  \label{fig:mprage}
\end{figure*}

\begin{table}[t]
  \caption{Reconstruction times for the $1.0$\,mm$^3$ volume with TV regularization (including shared overhead), parameter counts,
  and the k-space data each network is trained on.}
  \label{tab:sizes}
  \vspace{3pt}
  \centering
  \begin{tabular}{@{}lrrr@{}}
    \toprule
    & Slice-wise & Block-wise & Fully 3D \\
    \midrule
    \multicolumn{4}{@{}l}{\textbf{Reconstruction time}} \\
    \quad H100         & 5.8\,min & 3.0\,min & 3.2\,min \\
    \quad RTX 3080     & 12.3\,min & 11.8\,min & 10.0\,min \\
    \midrule
    \multicolumn{4}{@{}l}{\textbf{Parameter count}} \\
    \quad Networks     & 240 & 15 & 1 \\
    \quad Total        & $44.9\times10^{6}$ & $186\times10^{6}$ & $26.2\times10^{6}$ \\
    \quad Total memory & 180\,MB & 746\,MB & 105\,MB \\
    \midrule
    \multicolumn{4}{@{}l}{\textbf{k-space data}} \\
    \quad Slices       & 1 & 16 & 240 \\
    \quad Memory       & 53\,MB & 849\,MB & 12.7\,GB \\
    \bottomrule
  \end{tabular}
\end{table}

\subsection{Through-plane consistency}
Without regularization, the TV of the peak-SSIM reconstruction is closest to the reference's TV for fully 3D (\figref{fig:tv}a).
Regularization smooths the volume overall, but it cannot act across network boundaries,
resulting in greater residual roughness at slice and block seams in the through-plane 
when compared to the in-plane (\figref{fig:tv}b).

\subsection{Reconstruction time and memory}
The three methods have similar processing times for a full volume, particularly on the consumer GPU (\tabref{tab:sizes}).
Training the 2D networks in parallel gave a meaningful speedup only on the H100 (2.5\,min).
Fully 3D reconstruction needs the fewest parameters overall.

\subsection{Generalization to other datasets}
In clinical use, a reconstruction method has to work on different hardware and data without being re-tuned for each setting.
With the hyperparameters fine-tuned on a synthetic $1.0$\,mm$^3$ MPnRAGE scan, we test our INR reconstructors
against conventional reconstruction methods (CG-SENSE, PICS, LLR) on an MPRAGE acquisition
at the same resolution (\figref{fig:mprage}).
On held-out k-space data, PICS reaches the lowest NMSE (0.121), while the INRs (0.133--0.136) lie between
LLR (0.132) and CG-SENSE (0.138).

\section{Discussion}\label{sec:discussion}
Re-tuning for each hardware setting is a problem for block-wise reconstruction, whose best hyperparameters change
with the block size. With gradient accumulation, fully 3D reconstruction is not bound by GPU memory.

Spatial regularization raises the metrics and widens the near-peak windows of all methods, but it may also blur
fine anatomical detail, which can reduce diagnostic value without lowering the metrics.

At moderate acceleration and with a single contrast,
conventional methods perform comparably to the INR, but do so in much less time.
Still, the MPRAGE experiment shows that hyperparameters tuned on simulated multi-contrast data
carry over well to a different acquisition without re-tuning.

\section{Conclusion}\label{sec:conclusion}
3D INRs reconstruct multi-contrast volumes on consumer-grade GPUs and outperform slice-wise 2D networks.
Mild spatial regularization makes them less sensitive to overtraining, allowing them to reach near-peak quality 
without reference data; fully 3D reconstruction depends least on it.
On other data, 3D INRs perform on par with established methods without newly tuned hyperparameters.

% From here on only non-technical content, which ISBI allows on a fifth page ($200 fee).
\backmatterheading{Compliance with Ethical Standards}{sec:ethics}
% ISBI requires this section, also when no approval was needed. Example wording from the guidelines at the end of this file.
In vivo data were acquired for MPnRAGE from two healthy subjects (aged 26 and 30) and for MPRAGE from 3 participants of the PREDICTOM study (aged 60 and above). 
The study was approved by the Ethics Committee of the Faculty of Medicine, LMU Munich (project number 24-0701).

\backmatterheading{Acknowledgments}{sec:acknowledgments}
This work is supported by the DAAD programme Konrad Zuse Schools of Excellence in Artificial
Intelligence and the Munich Center for Machine Learning, both sponsored by the Federal
Ministry of Research, Technology and Space. PREDICTOM is supported by the Innovative Health
Initiative Joint Undertaking (IHI JU), under Grant Agreement No 101132356. JU receives support
from the European Union's Horizon Europe research and innovation programme, COCIR, EFPIA,
EuropaBio, MedTechEurope and Vaccines Europe. The UK participants are supported by UKRI
Grant No 10083467 (National Institute for Health and Care Excellence), Grant No 10083181
(King's College London), and Grant No 10091560 (University of Exeter). University of Geneva is
supported by the Swiss State Secretariat for Education, Research and Innovation Ref No
113152304. See www.ihi.europa.eu for more details.
N.N., A.B.S., F.W., C.M.P., and M.I.M. are employees of GE HealthCare.

Claude Opus 5.5 (Anthropic) was used to rephrase, edit, and partly draft the text, including Eq.~(\ref{eq:loss})
and the figure captions, and to lay out the figure panels/contents. 

\bibliographystyle{IEEEbib_doi} % IEEEbib.bst plus DOIs
\bibliography{strings,refs}

\end{document}